%% file: main.tex
\documentclass[conference]{IEEEtran}
\IEEEoverridecommandlockouts

\usepackage{amsmath,amssymb,amsfonts}
\usepackage{mathrsfs}
\usepackage{dsfont}
\usepackage{pifont}         
\usepackage{nicefrac}       

\usepackage[table,xcdraw]{xcolor} 
\usepackage{graphicx}
\usepackage{tikz}

\usepackage{array}
\usepackage{booktabs}       
\usepackage{multirow}       
\usepackage{multicol}       
\usepackage{tabularx}       
\usepackage{makecell}       
\usepackage{arydshln}       

\usepackage{algorithm}
\usepackage{algpseudocode}

\usepackage{cite}           
\usepackage{url}
\usepackage{stfloats}       
\usepackage{microtype}      
\usepackage[normalem]{ulem} 
\usepackage{placeins}

\usepackage{subfig}         
\usepackage{capt-of}        

\usepackage[colorlinks=true, citecolor=green, linkcolor=red, urlcolor=blue]{hyperref}

\definecolor{mygray}{gray}{0.9}
\definecolor{mygray1}{rgb}{0.9, 0.9, 0.9}

\newcommand\hl{\bgroup\markoverwith
	{\textcolor{yellow}{\rule[-.5ex]{2pt}{2.5ex}}}\ULon}

\newcommand{\safeincludegraphics}[2][]{%
  \IfFileExists{#2}{\includegraphics[#1]{#2}}{%
    \fbox{\parbox[c][2.2in][c]{0.95\linewidth}{\centering\scriptsize Missing figure file\\\texttt{\detokenize{#2}}}}%
  }%
}

\allowdisplaybreaks

\begin{document}

\title{Latent Diffusion with a Detail Prior for Continuous Remote Sensing Super-Resolution}

\author{Yunan Liu$^{1,2}$, Yueming Hu$^1$, Man Wu$^{1,2}$, Chen Li$^{1,2}$, Hao Yang$^1$, and Lu Wang$^{1,*}$\\
$^1$Hainan University, Haikou, China \\
$^2$Hainan Provincial Engineering Research Center for Spatial Data Application, Qionghai, China\\
$^{*}$Corresponding author}

\maketitle

\begin{abstract}
Continuous super-resolution reconstructs a remote sensing image on a user-selected grid, where narrow gaps and repeated boundaries may occupy only a few pixels in the observation.
A latent diffusion model can generate plausible detail at these scales, but the interpolated input provides little guidance about where individual edges should fall.
We propose high-frequency prior-guided latent diffusion (HFPLD), which uses one learned detail prior to guide both latent generation and image reconstruction.
A neural operator first predicts an image on the target grid from the low-resolution observation, and a lightweight adapter encodes this prediction to condition four reverse diffusion steps.
The reconstruction branch receives the same prior on the input grid and combines its features with the decoded latent at the requested scale.
Trained on AID and applied directly to DOTA and DIOR, HFPLD achieves the lowest learned perceptual image patch similarity (LPIPS) in all 24 dataset and scale combinations and the lowest Fr\'echet inception distance (FID) in 20 among the continuous methods evaluated.
At eightfold magnification on AID, it reduces FID from 69.08 to 52.25 and LPIPS from 0.408 to 0.359 relative to the latent diffusion baseline LDCSR.
\end{abstract}


\maketitle

\section{Introduction}
\label{sec:intro}

Continuous super-resolution estimates a remote sensing image on a grid chosen after training. This flexibility matters when the spacing of roof edges, road markings, or field boundaries approaches the pixel spacing of the observation. Such structures are used in roof delineation~\cite{hu2023fineroof}, aerial object localization~\cite{li2024lrfpn}, and land cover segmentation~\cite{11814223,11771085}. Remote sensing also supports monitoring at the scale of individual fields and water bodies~\cite{rs18234096,rs18234091}. Changing the output grid is straightforward, but estimating which adjacent features should remain separate becomes difficult once downsampling has mixed their intensities. A reconstruction can therefore have the correct overall layout and still place a boundary incorrectly.

Existing approaches address the grid and detail requirements in different ways. Convolutional and attention models estimate pixel values at fixed scales from local or multiscale features~\cite{SRCNN,EDSR,RDN,SwinIR,Swin2SR,HAT}. Edge-aware and spatial-frequency models explicitly encode detail in remote sensing images~\cite{rs18193410,rs18223904}, while adversarial and diffusion objectives encourage finer texture~\cite{SRGAN,ESRGAN,DDPM,LDM}. Implicit decoders make the output coordinates part of the prediction and allow one model to serve multiple scales~\cite{LIIF,CiaoSR,10114420,SADN}. Latent diffusion reduces the cost of generation by predicting a compact representation before decoding an image~\cite{LDIND,LDCSR}. A differential latent is especially economical for super-resolution because the input already specifies much of the scene. Its compactness, however, leaves the decoder dependent on its input features for the location of fine structures.

\begin{figure}[t]
\centering
\includegraphics[width=0.93\linewidth]{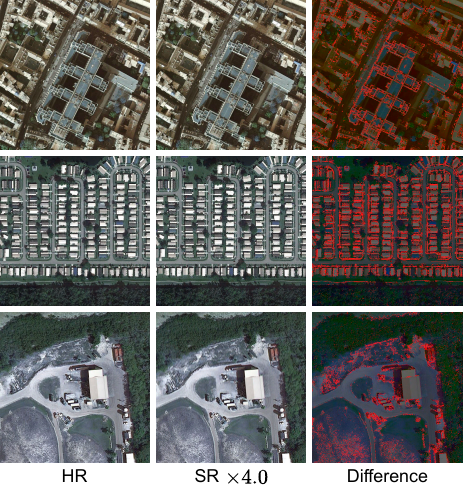}
\caption{Reference, reconstruction, and their difference for the displayed examples. The marked regions show residuals along roof edges and textured surfaces.}
\label{fig:diffs}
\end{figure}

Figure~\ref{fig:diffs} illustrates this distinction. In the displayed examples, large residuals follow roof contours and textured regions even when the main shapes are recognizable. Frequency-selective features have also been used to distinguish structures in aerial detection~\cite{weng2024frequency}, and neural operator diffusion has used a learned image prior to condition remote sensing reconstruction~\cite{NeurOp-Diff}. Here the question is where such a prior should enter a model that generates a differential latent. Supplying it to the denoiser can change the detail encoded in that latent. Supplying it to the image branch gives the decoder a spatial reference when it combines features on the requested grid. These two uses can be tested separately.

We propose high-frequency prior-guided latent diffusion (HFPLD) for continuous super-resolution. One learned detail prior guides both latent generation and image reconstruction. A neural operator predicts a three-channel image on the target grid from the low-resolution input. A lightweight adapter aligns that prediction with the diffusion condition, and four reverse steps estimate the differential latent. The reconstruction branch receives a resized copy of the prior alongside the original input and combines their features with the decoded latent. We train the operator, the continuous reconstruction module, and the conditional diffusion model in sequence. A single model trained on AID is then evaluated at eight magnifications on AID, DOTA, and DIOR. Our contributions are as follows.

\begin{itemize}
\item We introduce two routes for a shared detail prior in continuous remote sensing super-resolution. They expose the same spatial estimate to the latent denoiser and to the branch that reconstructs the image.
\item We align the prior to the diffusion condition with a learned adapter and to the reconstruction input by resizing. Training these components in stages keeps the prior fixed while the latent target and its conditional generator are learned.
\item We evaluate one AID-trained model across three datasets. Against LDCSR, HFPLD lowers both FID and LPIPS in all 24 tested settings. Ablations distinguish the effects of the two routes, including cases where direct guidance alone improves PSNR while increasing LPIPS.
\end{itemize}

\section{Related Work}
\label{sec:rw}

\subsection{Fixed-Scale Super-Resolution}

Convolutional representations~\cite{AlexNet} underpin early single-image super-resolution models~\cite{SRCNN,FSRCNN,VDSR} and their extensions to satellite images~\cite{msiSRCNN,LGCNet,FRDBPN}. Later architectures aggregate multiscale features, select spatial correspondences, or adapt the attention neighborhood to image content~\cite{EMAN,GSAN,huang2026localsr}. These designs improve reconstruction from observed structure. Generative approaches introduce additional supervision through adversarial learning, gradients, and reference texture~\cite{ESRGAN,cDRSRGAN,RGTGAN,SPSR}, or estimate a conditional distribution by iterative denoising~\cite{SR3,DMDC,EDiffSR,WaveDiffUR,GeoAwareDiffSR}. In remote sensing, vector maps and land cover priors can guide the placement or appearance of reconstructed structures~\cite{SGDM,LPDiffSR}. For natural image super-resolution, trajectory-consistent diffusion combines information from multiple sampling steps with frequency enhancement~\cite{huang2026tcdm}. These approaches inform how to recover detail at a given magnification. Supporting a continuously specified output grid also requires a reconstruction rule that shares parameters across scales.

\subsection{Continuous Super-Resolution}

Coordinate-based methods predict intensity at arbitrary locations from nearby features~\cite{LIIF,10114420}. Learned attention, scale-aware upsampling, and latent modulation extend this approach by changing how features are selected and combined at each query~\cite{CiaoSR,SADN,LMF-LTE}. Wavelet features provide an explicit multiscale representation for remote sensing images~\cite{MWLN}, while neural operators learn a mapping between sampled grids~\cite{SRNO}. Implicit diffusion generates continuous outputs in image space~\cite{IDM}. Latent variants move generation to a compact representation, including the differential latent used by LDCSR~\cite{LDIND,LDCSR}. NeurOp-Diff conditions a diffusion model on an operator prediction~\cite{NeurOp-Diff}, and related operator formulations have been studied in diffusion restoration and pansharpening~\cite{11093283,NEURIPS2025_89af8e4e}. HFPLD builds on differential latent reconstruction and tests a specific design choice. The operator prediction provides a learned condition at latent resolution and a direct image input at the resolution of the observation.

\section{Methods}
\label{sec:method}

\subsection{Overview}

\begin{figure*}[t]
\centering
\includegraphics[width=\linewidth]{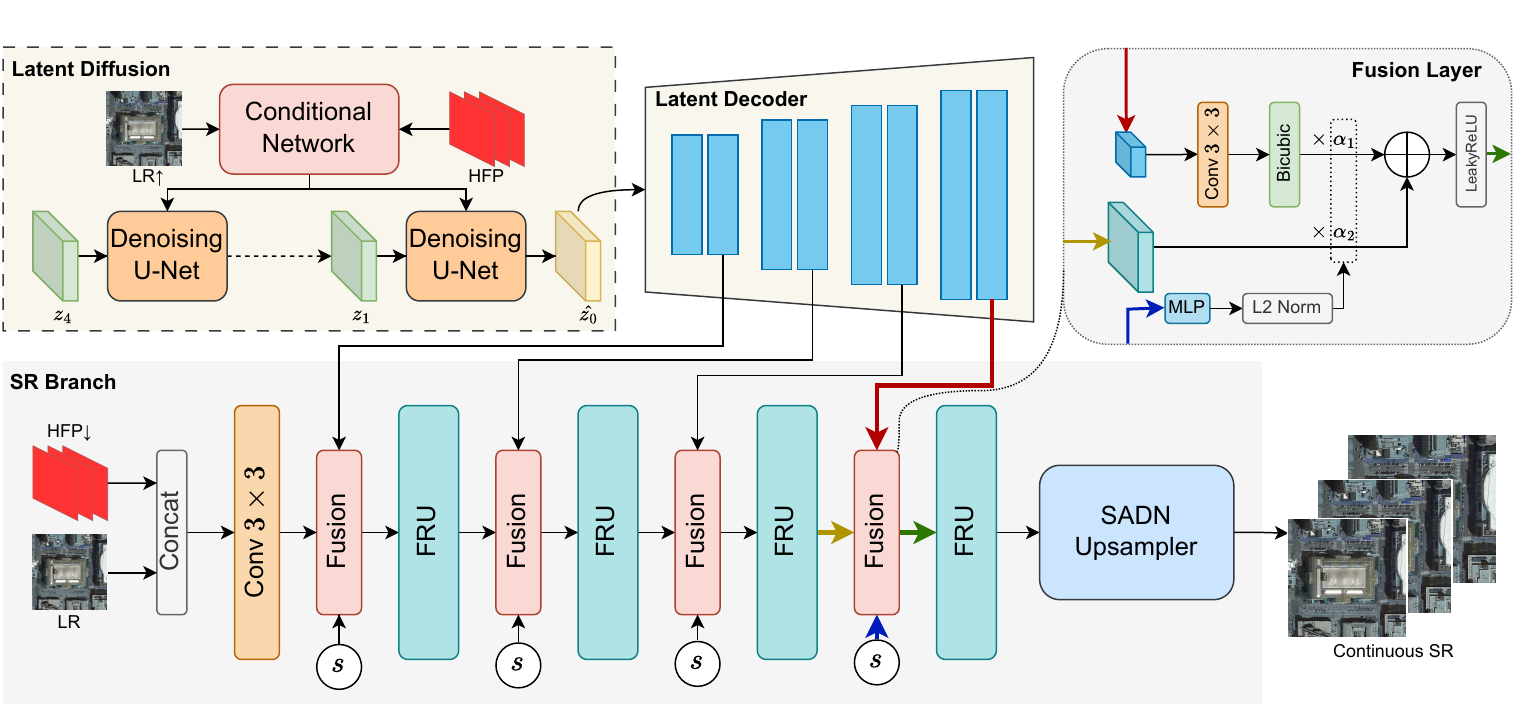}
\caption{HFPLD inference. The adapter supplies the diffusion condition, while a resized prior enters the image branch. The latent decoder and the SR branch fuse features before continuous upsampling. The auxiliary training encoder is omitted.}
\label{fig:overview}
\end{figure*}

Given an RGB observation $I_{\mathrm{LR}}$ of size $h\times w$ and a requested scale $s$, HFPLD estimates an image $\hat I_{\mathrm{HR}}$ on the target grid of size $H\times W$. Figure~\ref{fig:overview} shows the two routes from the observation to the output. A frozen neural operator first produces the high-frequency prior $P_{\mathrm{HF}}$ on the target grid. This is an RGB prediction trained against the full target image. Its edges and textures provide guidance, although the prior also contains low-frequency image content. The latent diffusion model (LDM) conditions on both $P_{\mathrm{HF}}$ and the bicubic enlargement $I_{\mathrm{LR}}^{\mathrm{up}}$. Starting from Gaussian noise, it estimates a differential latent representation in four reverse steps.

The continuous reconstruction module (CRM) comprises a latent decoder and a convolutional super-resolution (SR) branch. The decoder expands the differential latent into four levels of features. The SR branch starts from the observation and a copy of the prior resized to the observation grid. Its feature refinement units use information multidistillation blocks~\cite{IMDB}. At each fusion stage, a multilayer perceptron maps $s$ to two weights, $\alpha_1$ and $\alpha_2$, which are jointly normalized in the $\ell_2$ norm. The weighted features from the two branches pass through a leaky ReLU before the next refinement unit. The last unit feeds a continuous upsampler~\cite{SADN}. During training, an auxiliary encoder supplies the target differential latent from an image pair. At inference, the generator supplies this latent using only the observation and $s$.

\subsection{Neural Operator}
\label{sec:no}

\begin{figure*}[t]
\centering
\includegraphics[width=\linewidth]{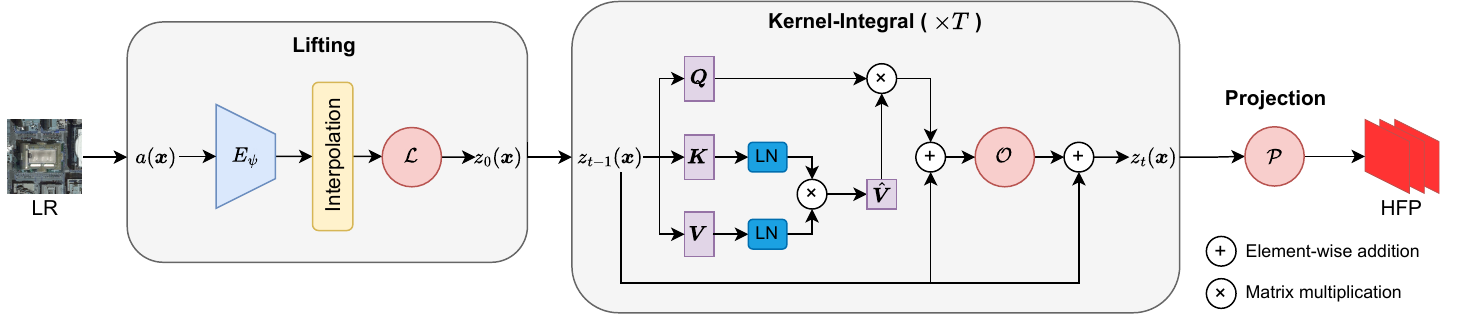}
\caption{The prior extractor lifts neighboring input features to the target grid, aggregates information with Galerkin-type attention, and projects the result to an RGB prediction.}
\label{fig:neural_operator}
\end{figure*}

The neural operator follows the lifting, kernel integration, and projection architecture of SRNO~\cite{SRNO}, illustrated in Figure~\ref{fig:neural_operator}. Let $\Omega_{h_c}$ and $\Omega_{h_f}$ be coarse and fine grids in the spatial domain $\Omega\subset\mathbb R^2$. The operator $\mathcal F_\theta$ maps samples $a_{h_c}$ on the coarse grid to an estimate of $u_{h_f}$ on the fine grid. For $N$ paired samples, the general learning objective is
\begin{equation}
\min_{\theta}\frac{1}{N}\sum_{k=1}^{N}\big\|u_{h_f}^{(k)}-\mathcal{F}_\theta\big(a_{h_c}^{(k)}\big)\big\|_{\mathcal{H}} .
\end{equation}
Section~\ref{sec:stage1} specifies the reconstruction loss used to train this operator.

\subsubsection{Lifting}

An EDSR encoder~\cite{EDSR} without its upsampling layers extracts features on the observation grid. For a target coordinate $\boldsymbol{x}$, let $\hat{\boldsymbol{x}}_l$ be the four neighboring input vertices, $\omega_l$ their bilinear weights, and $\delta_l(\boldsymbol{x})=\boldsymbol{x}-\hat{\boldsymbol{x}}_l$ their offsets. The lifting map combines the weighted encoder features and offsets,
\begin{equation}
z_0(\boldsymbol{x})=\mathcal{L}\Big(\big\{\omega_l E_\psi(a)(\hat{\boldsymbol{x}}_l),\delta_l(\boldsymbol{x})\big\}_{l=1}^4\Big).
\end{equation}
Here $E_\psi(a)(\hat{\boldsymbol{x}}_l)$ denotes a feature sampled from the encoded image. The offset allows two nearby target queries to use the same source vertices with different interpolation geometry.

\subsubsection{Kernel Integration and Projection}

A kernel integral propagates information between target locations. At operator layer $j$, it takes the form
\begin{equation}
\big(\mathcal{K}_j(z_j)\big)(\boldsymbol{x})=\int_{\Omega}K_j\big(z_j(\boldsymbol{x}),z_j(\boldsymbol{y})\big)z_j(\boldsymbol{y})\,\mathrm{d}\boldsymbol{y}.
\end{equation}
For $n_{h_f}$ target points with feature width $d_z$, storing all pairwise interactions requires a matrix with $n_{h_f}^2$ entries. The discrete implementation uses Galerkin-type attention. Let $\boldsymbol Z\in\mathbb R^{n_{h_f}\times d_z}$ stack the point features and let $\boldsymbol Q=\boldsymbol Z\boldsymbol W_q$, $\boldsymbol K=\boldsymbol Z\boldsymbol W_k$, and $\boldsymbol V=\boldsymbol Z\boldsymbol W_v$ be their projections. With layer-normalized keys and values, the update is
\begin{equation}
\hat{\boldsymbol Z}=\boldsymbol Q\big(\tilde{\boldsymbol K}^{\top}\tilde{\boldsymbol V}\big)/n_{h_f}.
\end{equation}
Computing the $d_z\times d_z$ product first reduces the cost of this interaction from $\mathcal O(n_{h_f}^2d_z)$ to $\mathcal O(n_{h_f}d_z^2)$. A feedforward map $\mathcal O$ then updates the feature field through a residual connection,
\begin{equation}
z_{j+1}(\boldsymbol{x})=z_j(\boldsymbol{x})+\mathcal O\Big(\big(\mathcal K_j(z_j)\big)(\boldsymbol{x})+z_j(\boldsymbol{x})\Big).
\end{equation}
The scale enters the lifting and kernel blocks. A final projection $\mathcal P$ maps the last feature field to three channels at each target coordinate, yielding $P_{\mathrm{HF}}=\mathcal F_\theta(I_{\mathrm{LR}},s)$. This prediction supplies the shared prior used below.

\subsection{High-Frequency Prior Guidance}
\label{sec:hfp_guidance}

\subsubsection{Conditioning the Latent Diffusion Model}

\begin{figure*}[t]
\centering
\includegraphics[width=\linewidth]{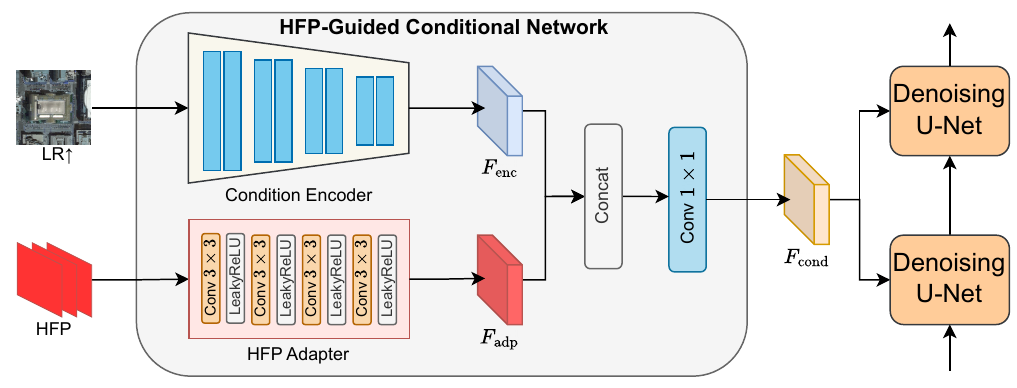}
\caption{Diffusion conditioning. The condition encoder downsamples the enlarged observation after each of its first three ResNet blocks. The prior adapter reaches the same $H/8\times W/8$ grid with three strided convolutions and a channel projection. A final projection fuses the two feature maps.}
\label{fig:hfp_adapter}
\end{figure*}

The condition encoder $\mathcal E_{\mathrm c}$ maps $I_{\mathrm{LR}}^{\mathrm{up}}$ to 64 channels with a $3\times3$ convolution and then applies four ResNet blocks with batch normalization and ReLU activations~\cite{LDM,LDCSR}. A downsampling layer halves the height and width after each of the first three blocks. The fourth block preserves the resulting $H/8\times W/8$ grid, and a $1\times1$ projection produces four output channels. The adapter $\mathcal A$ processes $P_{\mathrm{HF}}$ on a parallel route, as shown in Figure~\ref{fig:hfp_adapter}. Three $3\times3$ convolutions with stride two increase the channel widths from 3 to 64, 128, and 256. Each is followed by a leaky ReLU. A $1\times1$ projection produces four channels at $H/8\times W/8$.

The two encoders produce
\begin{equation}
F_{\mathrm{enc}}=\mathcal E_{\mathrm c}(I_{\mathrm{LR}}^{\mathrm{up}}),\qquad
F_{\mathrm{adp}}=\mathcal A(P_{\mathrm{HF}}).
\end{equation}
A learned $1\times1$ convolution combines their eight channels into the four-channel condition
\begin{equation}
F_{\mathrm{cond}}=\mathrm{Conv}_{1\times1}\big([F_{\mathrm{enc}};F_{\mathrm{adp}}]\big).
\label{eq:hfpld-condition}
\end{equation}
Brackets denote channel concatenation. We write $\mathcal C_{\mathrm{hfp}}$ for this complete conditional network. The denoiser receives $F_{\mathrm{cond}}$ at latent resolution and a sinusoidal embedding of $s$.

\subsubsection{Guiding the Reconstruction Branch}

The SR branch operates on the observation grid. We align the prior to that grid by nearest-neighbor resizing and concatenate it with the observation,
\begin{equation}
I_{\mathrm{in}}=\big[I_{\mathrm{LR}};\mathrm{Nearest}(P_{\mathrm{HF}},1/s)\big].
\label{eq:hfpld-input}
\end{equation}
The first convolution takes the resulting six-channel input. This route preserves the original observed pixels as one input and provides the learned detail estimate as a second. The resize has no trainable parameters. Subsequent feature fusion combines this spatial stream with features decoded from the estimated differential latent.

\subsection{Training and Inference}
\label{sec:training}

\subsubsection{Stage I. Learning the Image Prior}
\label{sec:stage1}

We train the neural operator on paired images using the SRNO protocol~\cite{SRNO}. For a scale drawn from the training interval, the operator predicts the target RGB image under the objective
\begin{equation}
\min_{\theta}\ \mathbb E_{s\sim\mathcal U(1,8)}\Big[\big\|I_{\mathrm{HR}}-\mathcal F_\theta(I_{\mathrm{LR}},s)\big\|_1\Big].
\end{equation}
We freeze $\theta$ after this stage. Both later stages therefore receive predictions from the same operator, and diffusion training cannot alter the prior extractor.

\subsubsection{Stage II. Learning the Reconstruction Module}
\label{sec:stage2}

\begin{figure*}[t]
\centering
\includegraphics[width=\linewidth]{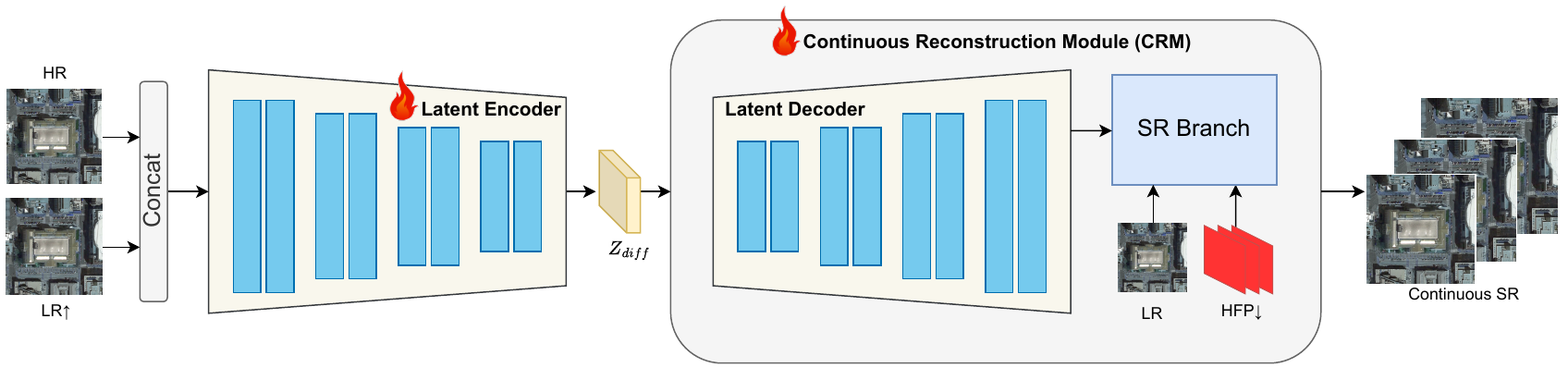}
\caption{Training the reconstruction module. The auxiliary encoder derives the latent target from the enlarged observation and HR image. Kullback-Leibler divergence regularizes its latent distribution. The CRM combines decoded latent features with SR features from the observation and the frozen prior.}
\label{fig:stage2}
\end{figure*}

The auxiliary encoder $\mathcal E_{\mathrm{diff}}$ follows the condition encoder's downsampling schedule and takes the six-channel concatenation of the enlarged observation and the HR target. Its output,
\begin{equation}
Z_{\mathrm{diff}}=\mathcal E_{\mathrm{diff}}\big([I_{\mathrm{LR}}^{\mathrm{up}};I_{\mathrm{HR}}]\big),
\label{eq:hfpld-latent}
\end{equation}
is a learned differential representation of shape $H/8\times W/8\times4$. It need not equal a pixelwise residual. The decoder uses four residual blocks and three upsampling layers to expose features at successive resolutions. These features are fused into the SR branch as illustrated in Figure~\ref{fig:stage2}. We denote the resulting computation by
\begin{equation}
\hat I_{\mathrm{HR}}=\mathcal D_{\mathrm{crm}}\big(Z_{\mathrm{diff}}, I_{\mathrm{LR}},P_{\mathrm{HF}}\big).
\end{equation}

We train the auxiliary encoder and CRM jointly. A patch discriminator supplies the adversarial loss $\mathcal L_{\mathrm{adv}}$. The Kullback-Leibler (KL) divergence $\mathcal L_{\mathrm{KL}}$ regularizes the auxiliary encoder's latent distribution. The Stage II objective is
\begin{equation}
\mathcal L_{\mathrm{II}}=\big\|I_{\mathrm{HR}}-\hat I_{\mathrm{HR}}\big\|_1+
\lambda_1\mathcal L_{\mathrm{adv}}+\lambda_2\mathcal L_{\mathrm{KL}} .
\label{eq:hfpld-recon}
\end{equation}
The encoder and CRM are frozen at the end of this stage. The encoder can then provide a consistent supervision target for diffusion, while the decoder retains the mapping learned from that target.

\subsubsection{Stage III. Learning the Latent Generator}
\label{sec:stage3}

\begin{figure*}[t]
\centering
\includegraphics[width=\linewidth]{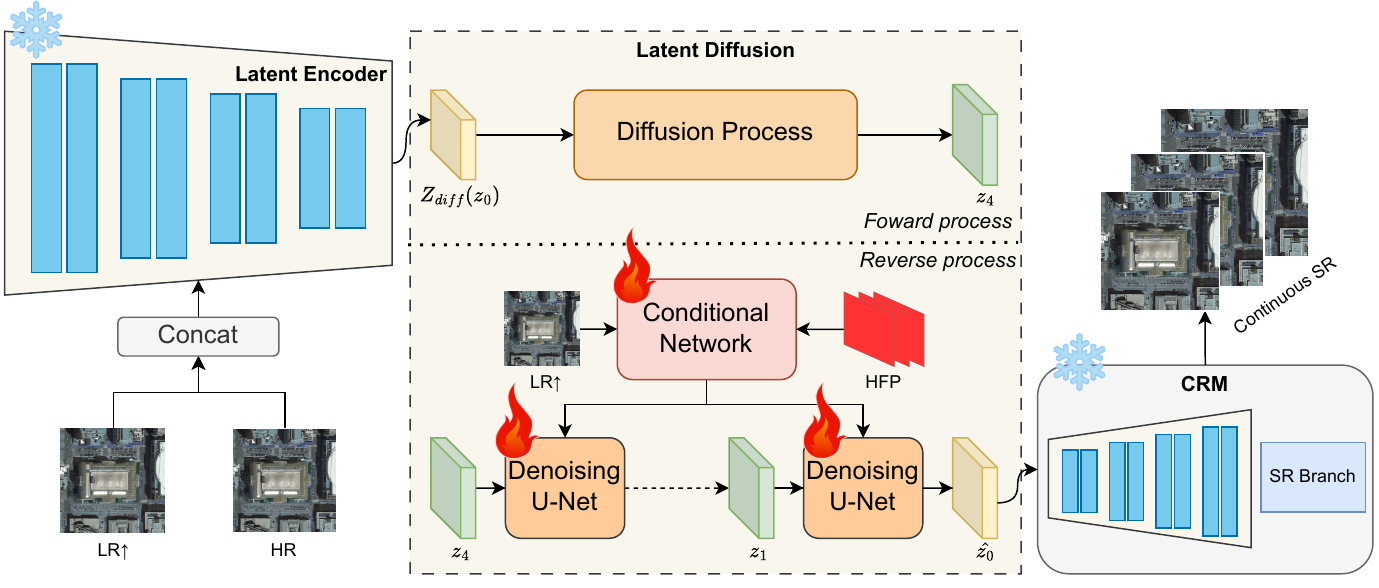}
\caption{Training the generator. The frozen auxiliary encoder supplies the clean target. The conditional network combines the enlarged input and the frozen operator prediction to guide latent denoising. The scale embedding is omitted.}
\label{fig:stage3}
\end{figure*}

For each training pair, the frozen encoder produces $z_0=Z_{\mathrm{diff}}$ from Equation~\eqref{eq:hfpld-latent}. Here $z_0$ denotes the diffusion target. Gaussian perturbations generate the noisy latents used in training. The U-Net denoiser is conditioned on $F_{\mathrm{cond}}$ from Equation~\eqref{eq:hfpld-condition} and on the scale embedding. We unroll all four reverse steps and optimize the predicted clean latent $\hat z_0$ and the condition against the same target,
\begin{equation}
\mathcal L_{\mathrm{III}}=\big\|\hat z_0-z_0\big\|_1+
\big\|F_{\mathrm{cond}}-z_0\big\|_1 .
\label{eq:hfpld-diffusion}
\end{equation}
Only the denoiser and conditional network, including the adapter, receive updates. Figure~\ref{fig:stage3} shows the training inputs. At inference, the LR observation and scale suffice for the complete procedure in Algorithm~\ref{alg:hfpld}.

\begin{algorithm}[t]
\caption{HFPLD inference at a requested scale}
\label{alg:hfpld}
\begin{algorithmic}[1]
\Require Observation $I_{\mathrm{LR}}$, scale $s$, trained operator, conditional network, denoiser, and CRM
\Ensure Reconstructed image $\hat I_{\mathrm{HR}}$
\State $P_{\mathrm{HF}}\gets\mathcal F_\theta(I_{\mathrm{LR}},s)$
\State $I_{\mathrm{LR}}^{\mathrm{up}}\gets\mathrm{Bicubic}(I_{\mathrm{LR}},s)$
\State $F_{\mathrm{cond}}\gets\mathcal C_{\mathrm{hfp}}(I_{\mathrm{LR}}^{\mathrm{up}},P_{\mathrm{HF}})$
\State Form the six-channel SR input $I_{\mathrm{in}}$ using Equation~\eqref{eq:hfpld-input}
\State Sample $z_4$ from a standard Gaussian on the latent grid
\For{$t=4,3,2,1$}
    \State $z_{t-1}\gets\mathrm{ReverseStep}(z_t,t,F_{\mathrm{cond}},s)$
\EndFor
\State Decode $\hat{z_0}$ into four levels of differential features
\State Fuse these features with the SR features of $I_{\mathrm{in}}$ using weights conditioned on $s$
\State \Return the continuous upsampler output $\hat I_{\mathrm{HR}}$ at scale $s$
\end{algorithmic}
\end{algorithm}

\section{Results}
\label{sec:exp}

\subsection{Experimental Setup}

\noindent\textbf{Datasets.}
We use the AID split released with LDCSR~\cite{AID,LDCSR}. It contains 10,000 aerial images of $600\times600$ pixels from 30 scene categories, divided into 8,000 training, 1,000 validation, and 1,000 test images. For transfer evaluation, we use 500 randomly selected DOTA images cropped to $512\times512$ pixels and 500 DIOR images of $800\times800$ pixels~\cite{DOTA,DIOR}. Every model is trained on AID. The DOTA and DIOR evaluations use those weights directly. For each test scale, bicubic downsampling of the HR image supplies the LR observation.

\noindent\textbf{Metrics and comparisons.}
Peak signal-to-noise ratio (PSNR, in dB) measures pixel fidelity. Fr\'echet inception distance (FID) compares distributions of image features~\cite{FID}, and learned perceptual image patch similarity (LPIPS) measures the feature distance between a reconstruction and its paired reference~\cite{LPIPS}. Higher PSNR and lower FID and LPIPS are preferred. We compare bicubic interpolation and six continuous baselines, LIIF, SADN, CiaoSR, LMF-LTE, IDM, and LDCSR~\cite{LIIF,SADN,CiaoSR,LMF-LTE,IDM,LDCSR}, at $\times2$, $\times2.6$, $\times3$, $\times3.4$, $\times4$, $\times6$, $\times8$, and $\times10$. At $\times2$, $\times4$, and $\times8$, we additionally compare six scale-specific models~\cite{HAT-L,SR3,ESRGAN,EDiffSR,SPSR,TTST}. Learned baselines follow their released implementations and recommended settings on the AID training split. Each continuous method uses one model across scales.

\noindent\textbf{Implementation.}
We train in PyTorch on one NVIDIA RTX 3090 with 24 GB of memory. Training uses $48\times48$ LR patches, random horizontal and vertical flips, and $90^\circ$ rotations. A scale sampled uniformly from $[1,8]$ is shared within each batch. Stage I follows the SRNO training procedure~\cite{SRNO}. Stage II runs for 400 epochs with batch size 4, 1,000 iterations per epoch, and a learning rate of $1.8\times10^{-5}$. The first five epochs use only the image $\ell_1$ loss. From epoch 6 onward, the adversarial and KL terms in Equation~\eqref{eq:hfpld-recon} have weights $\lambda_1=10^{-6}$ and $\lambda_2=0.5$, respectively. Stage III runs for 50 epochs with batch size 8, 1,000 iterations per epoch, and a learning rate of $8\times10^{-5}$. The denoising U-Net has 64 base channels. Following LDCSR~\cite{LDCSR}, the diffusion schedule uses four steps, with $\beta_t$ decreasing linearly from 0.99 to 0.1.

\subsection{Magnification and Transfer}

\subsubsection{AID}

\input{tables/AID-cs}
\noindent\textbf{Continuous scales on AID.}
HFPLD achieves the lowest LPIPS at all eight scales and the lowest FID at seven in Table~\ref{tab:AID-cs}. The exception is $\times2$, where LMF-LTE obtains an FID of 4.26 and HFPLD obtains 4.97, even though HFPLD has the smaller paired feature distance. At $\times3.4$, a grid between the commonly used integer factors, the FID falls from 16.94 with LDCSR to 14.21 with HFPLD, and LPIPS falls from 0.151 to 0.135. The difference is larger at $\times8$, where the corresponding values fall from 69.08 to 52.25 and from 0.408 to 0.359. At $\times10$, beyond the largest training scale, HFPLD retains the lower scores, although its own LPIPS increases to 0.456. At $\times2.6$, the FID difference from LDCSR is only 0.18, so a fractional grid alone does not explain the larger gap at $\times8$. Against IDM, the other continuous diffusion baseline, HFPLD also reduces LPIPS at $\times8$, from 0.425 to 0.359. The ordering at this scale therefore holds for two different ways of performing diffusion. The size of the gain thus depends on magnification. Moderate enlargement leaves more of the local structure visible in the observation. At larger scales, different details can agree with the same input, giving a learned estimate of their placement a greater role during reconstruction. The rising error at the largest scale also shows the limits of that guidance.

\input{tables/AID-fs}
\noindent\textbf{Integer scales on AID.}
Adding scale-specific competitors to Table~\ref{tab:AID-fs} changes which methods lead at small magnification, while HFPLD retains the lowest FID and LPIPS at $\times4$ and $\times8$. At $\times2$, SPSR achieves an LPIPS of 0.044 and TTST obtains an FID of 4.23, compared with 0.060 and 4.97 for HFPLD. By $\times4$, HFPLD reaches 20.93 FID and 0.167 LPIPS, compared with 20.94 and 0.185 for SPSR. The FID difference here is small at the precision reported. The separation is clearer against LDCSR at $\times8$, where HFPLD achieves 52.25 FID and 0.359 LPIPS. Over the three scales, HFPLD has the best mean LPIPS rank of 1.67 and shares the best mean FID rank of 3.67 with SR3. Comparing the two continuous latent models also reveals a smaller gain in pixel accuracy. HFPLD improves on LDCSR from 33.12 to 34.08 dB at $\times2$ and from 23.76 to 23.88 dB at $\times8$. In the latter case, bicubic interpolation still gives 24.50 dB. The gain relative to the latent baseline therefore coexists with a lower PSNR than interpolation at the largest integer scale. Pixel fidelity favors a different model. CiaoSR achieves 29.64 dB at $\times4$, compared with 28.24 dB for HFPLD. PSNR penalizes errors at individual pixel positions, whereas the two feature metrics also respond to reconstructed texture. The choice of metric therefore matters when comparing scale-specific models with a single continuous reconstruction model.

\FloatBarrier
\subsubsection{DOTA}

\input{tables/DOTA-cs}
\noindent\textbf{Continuous scales on DOTA.}
After transfer from AID, HFPLD achieves the lowest LPIPS at every scale in Table~\ref{tab:DOTA-cs}. Its FID also ranks first at seven scales. At $\times2$, SADN attains the lowest FID of 4.61, while HFPLD reaches 5.07 and a lower LPIPS of 0.044. The fractional grids show how the models behave between standard enlargement factors. At $\times3.4$, HFPLD reduces FID from 32.65 to 27.10 and LPIPS from 0.134 to 0.112 relative to LDCSR. At $\times8$, the same comparison gives 100.27 versus 115.77 FID and 0.341 versus 0.416 LPIPS. At $\times10$, HFPLD also leads, although its LPIPS of 0.429 is close to the 0.431 obtained by IDM. The ordering also holds against methods that decode directly from coordinates. At $\times4$, CiaoSR gives 0.234 LPIPS and 53.95 FID, compared with 0.147 and 34.24 for HFPLD. The $\times3.4$ and $\times4$ comparisons concern transfer to a different collection of scenes within the training scale range. The $\times10$ comparison additionally requires extrapolation in scale, making it a distinct test. A single model therefore retains its relative advantage after the change in imagery and at a scale outside the training interval. These results concern transfer under a common image degradation. Because the test observations are generated by bicubic downsampling, the experiment isolates a change in image content while keeping the way detail is removed consistent.

\input{tables/DOTA-fs}
\noindent\textbf{Integer scales on DOTA.}
HFPLD leads the full comparison in both perceptual metrics at $\times4$, while its $\times8$ result separates paired feature similarity from distributional similarity in Table~\ref{tab:DOTA-fs}. At $\times4$, HFPLD attains 34.24 FID and 0.147 LPIPS. The nearest FID is 39.28 from LDCSR, whose LPIPS is 0.169. At $\times8$, HFPLD retains the lowest LPIPS of 0.341, ahead of IDM at 0.354 and SPSR at 0.357. However, SR3 obtains a lower FID of 91.96 than the 100.27 of HFPLD. At $\times2$, SPSR leads in LPIPS at 0.033, while HFPLD obtains 0.044. Across the three integer scales, HFPLD has the best mean LPIPS rank of 1.33. CiaoSR leads in PSNR at all three, including 29.01 dB at $\times8$ compared with 26.56 dB for HFPLD. The contrast is observable within the diffusion group as well. At $\times8$, LDCSR gives a higher FID and a higher LPIPS than HFPLD, while SR3 combines a lower FID with a higher LPIPS of 0.373. A ranking based only on whether a model uses diffusion would therefore miss the different behavior of the three reconstructions at the same enlargement. These rankings reflect different evaluation questions. A lower paired feature distance indicates closer agreement with each image reference in the LPIPS representation. The lower FID of SR3 at $\times8$ instead indicates closer agreement of feature distributions over the full set of test images.

\FloatBarrier
\subsubsection{DIOR}

\input{tables/DIOR-cs}
\noindent\textbf{Continuous scales on DIOR.}
HFPLD has the lowest LPIPS at all eight scales in Table~\ref{tab:DIOR-cs}, but its FID becomes the lowest only from $\times3$ onward. At $\times2$ and $\times2.6$, LMF-LTE obtains FID values of 7.16 and 11.63, compared with 8.20 and 13.15 for HFPLD. On the same two grids, HFPLD obtains LPIPS values of 0.063 and 0.097, substantially below 0.115 and 0.192 for LMF-LTE. At $\times3$, HFPLD narrowly leads LMF-LTE in FID, 14.74 versus 14.76. The larger scales give a clearer separation from LDCSR. At $\times8$, FID falls from 76.66 to 69.17 and LPIPS falls from 0.442 to 0.375. At $\times10$, the corresponding FID falls from 100.33 to 88.45. At $\times4$, where the two models are more clearly separated, HFPLD obtains 22.62 FID and 0.180 LPIPS, compared with 24.16 and 0.212 for LDCSR. At $\times6$, the FID difference increases to 4.29. The fractional and integer grids thus trace a gradual change in the FID ranking, while the ordering under the paired distance is already established at the smallest grid. IDM provides another comparison at $\times8$, with an FID of 97.36 and an LPIPS of 0.452. The advantage at this scale therefore also extends to an image-space diffusion model. When little enlargement is needed, an implicit regressor can already match the reference feature distribution closely. The learned prior yields a more consistent advantage in paired feature similarity across the tested sizes, including those unseen during training.

\input{tables/DIOR-fs}
\noindent\textbf{Integer scales on DIOR.}
In Table~\ref{tab:DIOR-fs}, HFPLD achieves the best mean FID rank of 3.00 and shares the best mean LPIPS rank of 1.67 with SPSR. The tie averages two different patterns across scales. At $\times2$, SPSR obtains 0.047 LPIPS and HFPLD obtains 0.063. At $\times4$, HFPLD lowers LPIPS to 0.180 relative to 0.203 for SPSR and 0.212 for LDCSR. At $\times8$, the respective values are 0.375, 0.405, and 0.442. FID follows a similar ordering at the two larger scales, where HFPLD obtains 22.62 and 69.17. In contrast, the strongest pixel reconstruction at $\times8$ is given by CiaoSR at 25.49 dB, compared with 23.53 dB for HFPLD. The ranking against scale-specific diffusion models is also scale dependent. At $\times8$, SR3 and EDiffSR give FID values of 79.40 and 79.95, respectively, compared with 69.17 for HFPLD. At $\times2$, the lowest FID instead belongs to LMF-LTE at 7.16, below the 8.20 of HFPLD. The best mean FID rank therefore reflects the balance of its three positions, rather than a first place at every scale. The comparison therefore favors the learned prior most clearly when the target is perceptual agreement at substantial enlargement. The tie in mean LPIPS rank also illustrates what an average leaves out. Two methods can receive the same aggregate rank even when one is preferable at small magnification and the other is preferable on both larger grids.

\FloatBarrier
\subsection{Ablation and Computational Cost}
\label{sec:ablation}

\input{tables/Ablation}
\noindent\textbf{Guidance routes and adapter.}
Table~\ref{tab:ablation_guidance} shows that both routes together with the learned adapter give the highest PSNR and the lowest FID at all four AID scales. At $\times8$, FID falls from 69.08 for LDCSR to 55.31 when only the denoiser receives the adapted prior (Model~1). Feeding the prior only to the SR branch (Model~2) yields 66.33, and using both routes with the adapter yields 52.25. Model~3 retains both routes but bicubically resizes the three-channel prior for direct fusion with the four-channel condition. Its FID is 62.77 at $\times8$, isolating the gain associated with learned alignment in the two-route configuration. The metrics also distinguish the roles of the routes. At $\times4$, Model~2 improves PSNR from 27.30 to 28.15 dB while LPIPS rises from 0.182 to 0.210. Model~1 reaches 0.167 LPIPS, matching the full model to the reported precision. The same distinction is visible at $\times2.6$. Adding the direct route alone increases PSNR from 31.23 to 31.42 dB, but FID rises from 7.09 to 7.11 and LPIPS from 0.104 to 0.106. At $\times3.4$, replacing direct fusion in Model~3 with the adapter reduces FID from 15.46 to 14.21 while also reducing LPIPS from 0.145 to 0.135. Direct spatial guidance thus helps pixel reconstruction in this setting, while the learned conditioning route accounts for most of the improvement in paired feature similarity. The two routes contribute differently across metrics and scales.

\input{tables/Complexity}
\noindent\textbf{Runtime and model size.}
Table~\ref{tab:complexity} places the cost of prior guidance between the LDCSR baseline and the longer diffusion pipelines in the reported AID $\times4$ setting. HFPLD uses 34.20 million parameters and runs in 0.2534 s, compared with 31.25 million and 0.2082 s for LDCSR. The additional 2.95 million parameters correspond mainly to the neural operator, about 2.58 million, and the adapter, 371.84 thousand. The adapter profile reports 6.96 GFLOPs. The absolute runtime increase is 0.0452 s in this configuration. By comparison, EDiffSR takes 13.5648 s, while SR3 and IDM each exceed 140 s. Several feedforward models are faster than HFPLD, including SADN at 0.0581 s and TTST at 0.1196 s. Relative to LDCSR, these changes amount to 9.44\% more parameters and about 21.7\% longer runtime. The two costs need not grow proportionally because they count different resources. Most of the additional weights reside in the operator, whereas runtime also includes evaluating its prediction on the requested output grid. Parameter count alone does not predict these timings. EDiffSR has fewer parameters than HFPLD, yet its reported runtime is longer. In HFPLD the operator and adapter add feature computations, but the denoiser still runs four times on a compact latent grid. This accounts for the nature of the added work and limits the timing comparison to the measured scale and configuration.

\FloatBarrier
\subsection{Qualitative Comparison}
\label{sec:visualization}

\begin{figure*}[t]
\centering
\includegraphics[width=\linewidth]{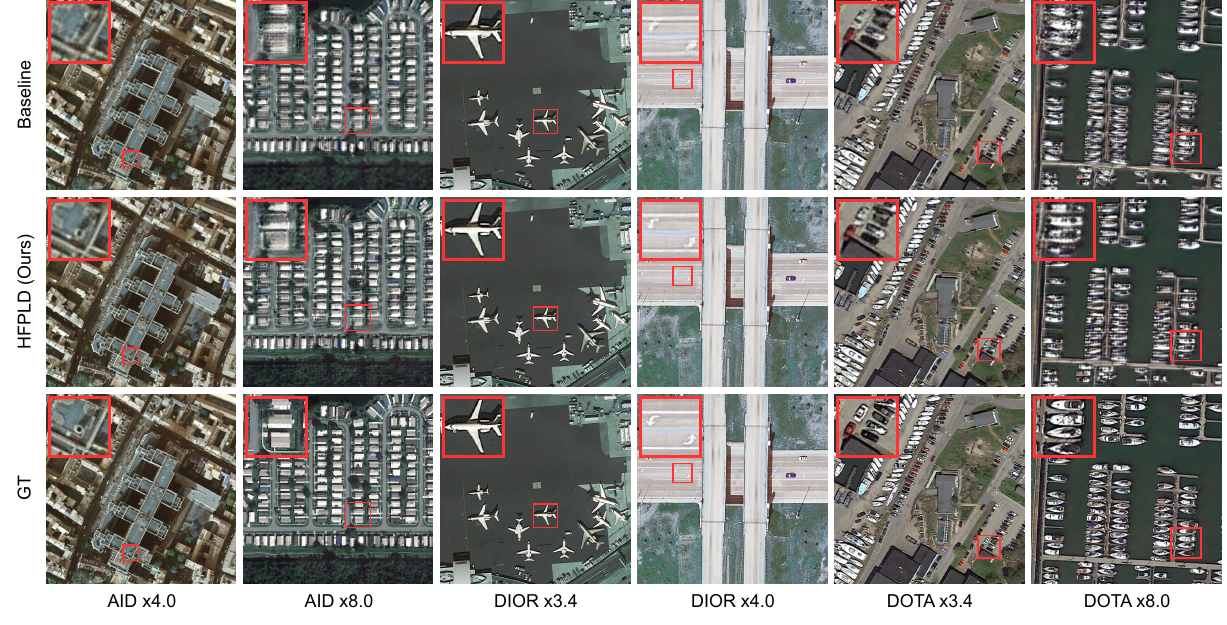}
\caption{Reconstructions on AID, DIOR, and DOTA. Rows show LDCSR, HFPLD, and the reference. Columns show AID at $\times4$ and $\times8$, DIOR at $\times3.4$ and $\times4$, and DOTA at $\times3.4$ and $\times8$. Red frames mark the enlarged regions.}
\label{fig:visual_comparison}
\end{figure*}

\noindent\textbf{Boundaries and repeated structures.}
Figure~\ref{fig:visual_comparison} shows that the most visible differences from LDCSR occur where adjacent features are separated by narrow gaps. In the AID $\times4$ example, the roof outline is recognizable in both reconstructions. The enlarged crop makes it easier to compare the internal roof pattern, where HFPLD retains stronger separation between neighboring edges. The second AID column provides a different test at $\times8$. The repeated roof boundaries remain more distinct in the HFPLD crop, although the reference still contains sharper transitions. The DOTA examples show a similar pattern around closely spaced objects, where gaps visible in the reference become indistinct under heavy enlargement. On DIOR, the broad scene layout is already present in the baseline, so the local outlines are more informative than the full image when comparing methods. For example, the straight boundaries of the DIOR interchange remain visible in all three rows, but their local transitions are easier to compare in the enlarged patch. The aligned reference crop also shows where a sharper reconstruction still differs from the original arrangement. The common factor is the relation between feature spacing and the LR grid. A learned spatial prior can favor a more coherent placement of edges across a repeated pattern. At $\times8$, however, the examples still leave fine detail unresolved, and a plausible edge in a reconstruction does not establish its exact position in the observed scene.

\section{Discussion}
\label{sec:discussion}

The two guidance routes act at different points in the inverse problem. The adapter converts a prediction on the output grid into a condition for latent sampling. The direct route brings that prediction back to the observation grid before feature extraction. Because the prior is estimated from the same observation, its contribution is a learned preference for particular spatial structures. It adds no independent measurement of an obscured boundary. This distinction is particularly relevant at large magnification, where several HR patterns can correspond to similar LR pixels.
The ablations compare routing choices and learned alignment for a fixed operator. A matched convolutional prior would be needed to isolate the value of the operator architecture itself. Similarly, the transfer tests change the image collection while retaining bicubic degradation. They establish how the AID-trained model behaves on DOTA and DIOR under that protocol. Actual sensor blur, noise, and compression can alter the reliability of the prior. Testing such degradations and measuring the contribution of the prior to downstream mapping are separate questions.

\section{Conclusion}
\label{sec:con}

HFPLD uses a learned image prior to guide four-step latent diffusion and continuous reconstruction for remote sensing super-resolution. A neural operator predicts detail on the requested grid, a learned adapter conditions the differential latent, and a direct route supplies the reconstruction branch with the same spatial estimate. A single model trained on AID achieves the lowest LPIPS among the evaluated continuous methods in all 24 settings on AID, DOTA, and DIOR, and the lowest FID in 20. At $\times8$ on AID, it reduces FID from 69.08 to 52.25 and LPIPS from 0.408 to 0.359 relative to LDCSR. These gains concern perceptual reconstruction under bicubic downsampling. A lighter prior extractor and evaluation under measured sensor degradations are natural next steps.




\bibliographystyle{IEEEtran}
\bibliography{ref}

\end{document}

%% file: tables/AID-cs.tex
\begin{table*}[t]
\caption{Continuous models on AID at eight test scales. All models are trained on AID. Bold marks the lowest value in each column. The training range ends at $\times8$.}
\label{tab:AID-cs}
\centering\small
\setlength{\tabcolsep}{2.5pt}
\renewcommand{\arraystretch}{1.08}
\resizebox{\linewidth}{!}{%
\begin{tabular}{@{}lrrrrrrrrrrrrrrrr@{}}
\toprule
\multirow{2}{*}{Method} & \multicolumn{2}{c}{$\times2$} & \multicolumn{2}{c}{$\times2.6$} & \multicolumn{2}{c}{$\times3$} & \multicolumn{2}{c}{$\times3.4$} & \multicolumn{2}{c}{$\times4$} & \multicolumn{2}{c}{$\times6$} & \multicolumn{2}{c}{$\times8$} & \multicolumn{2}{c}{$\times10$} \\
\cmidrule(lr){2-3} \cmidrule(lr){4-5} \cmidrule(lr){6-7} \cmidrule(lr){8-9} \cmidrule(lr){10-11} \cmidrule(lr){12-13} \cmidrule(lr){14-15} \cmidrule(lr){16-17}
 & FID$\downarrow$ & LPIPS$\downarrow$ & FID$\downarrow$ & LPIPS$\downarrow$ & FID$\downarrow$ & LPIPS$\downarrow$ & FID$\downarrow$ & LPIPS$\downarrow$ & FID$\downarrow$ & LPIPS$\downarrow$ & FID$\downarrow$ & LPIPS$\downarrow$ & FID$\downarrow$ & LPIPS$\downarrow$ & FID$\downarrow$ & LPIPS$\downarrow$ \\ \midrule
Bicubic~\cite{bicubic} & 15.73 & 0.199 & 28.68 & 0.320 & 37.40 & 0.378 & 46.23 & 0.426 & 59.63 & 0.494 & 87.14 & 0.634 & 115.67 & 0.704 & 138.99 & 0.767 \\
LIIF~\cite{LIIF} & 4.60 & 0.122 & 9.22 & 0.200 & 16.80 & 0.243 & 27.49 & 0.283 & 42.49 & 0.334 & 80.88 & 0.460 & 112.70 & 0.531 & 136.70 & 0.595 \\
SADN~\cite{SADN} & 4.35 & 0.115 & 8.73 & 0.189 & 15.95 & 0.232 & 25.64 & 0.271 & 39.84 & 0.319 & 76.93 & 0.442 & 109.02 & 0.513 & 131.58 & 0.576 \\
IDM~\cite{IDM} & 6.60 & 0.105 & 8.70 & 0.160 & 13.83 & 0.208 & 19.97 & 0.233 & 29.25 & 0.277 & 53.92 & 0.369 & 76.95 & 0.425 & 82.22 & 0.505 \\
CiaoSR~\cite{CiaoSR} & 4.39 & 0.115 & 8.53 & 0.188 & 15.62 & 0.229 & 24.98 & 0.268 & 38.77 & 0.316 & 75.01 & 0.432 & 108.29 & 0.499 & 132.34 & 0.559 \\
LMF-LTE~\cite{LMF-LTE} & \textbf{4.26} & 0.112 & 8.53 & 0.185 & 15.47 & 0.226 & 25.16 & 0.267 & 39.07 & 0.318 & 75.62 & 0.452 & 102.48 & 0.535 & 121.23 & 0.606 \\
LDCSR~\cite{LDCSR} & 5.71 & 0.073 & 7.09 & 0.104 & 10.53 & 0.124 & 16.94 & 0.151 & 24.28 & 0.182 & 33.79 & 0.284 & 69.08 & 0.408 & 82.22 & 0.474 \\
HFPLD (ours) & 4.97 & \textbf{0.060} & \textbf{6.91} & \textbf{0.094} & \textbf{9.58} & \textbf{0.112} & \textbf{14.21} & \textbf{0.135} & \textbf{20.93} & \textbf{0.167} & \textbf{30.87} & \textbf{0.269} & \textbf{52.25} & \textbf{0.359} & \textbf{73.31} & \textbf{0.456} \\
\bottomrule
\end{tabular}}
\end{table*}

%% file: tables/AID-fs.tex
\begin{table*}[t]
\caption{Integer-scale comparison on AID. Each continuous model supplies all three outputs. PSNR is in dB. Mean ranks average the three scale-specific ranks over all 14 methods, with ties at displayed precision assigned their average rank. Bold marks column optima, including ties.}
\label{tab:AID-fs}
\centering\small
\setlength{\tabcolsep}{2.5pt}
\renewcommand{\arraystretch}{1.08}
\resizebox{\linewidth}{!}{%
\begin{tabular}{@{}llrrrrrrrrrrrr@{}}
\toprule
\multirow{2}{*}{Category} & \multirow{2}{*}{Method} & \multicolumn{3}{c}{$\times2$} & \multicolumn{3}{c}{$\times4$} & \multicolumn{3}{c}{$\times8$} & \multicolumn{3}{c}{Mean rank} \\
\cmidrule(lr){3-5} \cmidrule(lr){6-8} \cmidrule(lr){9-11} \cmidrule(lr){12-14}
 &  & PSNR$\uparrow$ & FID$\downarrow$ & LPIPS$\downarrow$ & PSNR$\uparrow$ & FID$\downarrow$ & LPIPS$\downarrow$ & PSNR$\uparrow$ & FID$\downarrow$ & LPIPS$\downarrow$ & PSNR$\downarrow$ & FID$\downarrow$ & LPIPS$\downarrow$ \\ \midrule
Interpolation & Bicubic~\cite{bicubic} & 32.50 & 15.73 & 0.199 & 27.43 & 59.63 & 0.494 & 24.50 & 115.67 & 0.704 & 10.33 & 14.00 & 14.00 \\ \midrule
\multirow{6}{*}{Fixed scale} & HAT-L~\cite{HAT-L} & 35.48 & 4.34 & 0.115 & 29.49 & 39.82 & 0.321 & 25.80 & 110.01 & 0.515 & 4.67 & 8.00 & 11.33 \\
 & SR3~\cite{SR3} & 34.05 & 4.27 & 0.071 & 28.15 & 26.01 & 0.252 & 20.61 & 58.76 & 0.397 & 10.33 & \textbf{3.67} & 3.67 \\
 & ESRGAN~\cite{ESRGAN} & 34.03 & 4.59 & 0.082 & 28.40 & 46.88 & 0.293 & 25.03 & 113.39 & 0.475 & 7.67 & 11.00 & 6.67 \\
 & EDiffSR~\cite{EDiffSR} & 30.91 & 5.51 & 0.055 & 25.24 & 25.97 & 0.273 & 22.96 & 59.60 & 0.417 & 13.00 & 6.33 & 4.00 \\
 & SPSR~\cite{SPSR} & 32.60 & 5.03 & \textbf{0.044} & 25.95 & 20.94 & 0.185 & 21.00 & 52.62 & 0.371 & 12.33 & 4.67 & 2.00 \\
 & TTST~\cite{TTST} & 35.50 & \textbf{4.23} & 0.111 & 29.53 & 38.21 & 0.311 & 25.74 & 110.41 & 0.489 & 4.33 & 6.33 & 8.00 \\ \midrule
\multirow{7}{*}{Continuous scale} & LIIF~\cite{LIIF} & 35.24 & 4.60 & 0.122 & 29.32 & 42.49 & 0.334 & 25.71 & 112.70 & 0.531 & 6.00 & 10.67 & 12.67 \\
 & SADN~\cite{SADN} & 35.59 & 4.35 & 0.115 & 29.58 & 39.84 & 0.319 & 25.89 & 109.02 & 0.513 & 2.33 & 8.33 & 10.67 \\
 & IDM~\cite{IDM} & 30.73 & 6.60 & 0.105 & 27.61 & 29.25 & 0.277 & 24.22 & 76.95 & 0.425 & 11.00 & 8.33 & 6.33 \\
 & CiaoSR~\cite{CiaoSR} & \textbf{35.64} & 4.39 & 0.115 & \textbf{29.64} & 38.77 & 0.316 & \textbf{25.95} & 108.29 & 0.499 & \textbf{1.00} & 7.33 & 9.67 \\
 & LMF-LTE~\cite{LMF-LTE} & 35.57 & 4.26 & 0.112 & 29.62 & 39.07 & 0.318 & 25.88 & 102.48 & 0.535 & 2.67 & 6.00 & 10.67 \\
 & LDCSR~\cite{LDCSR} & 33.12 & 5.71 & 0.073 & 27.30 & 24.28 & 0.182 & 23.76 & 69.08 & 0.408 & 11.00 & 6.67 & 3.67 \\
 & HFPLD (ours) & 34.08 & 4.97 & 0.060 & 28.24 & \textbf{20.93} & \textbf{0.167} & 23.88 & \textbf{52.25} & \textbf{0.359} & 8.33 & \textbf{3.67} & \textbf{1.67} \\
\bottomrule
\end{tabular}}
\end{table*}

%% file: tables/DOTA-cs.tex
\begin{table*}[t]
\caption{Continuous models on DOTA at eight test scales. All weights are transferred from AID without adaptation. Bold marks the lowest value in each column. The training range ends at $\times8$.}
\label{tab:DOTA-cs}
\centering\small
\setlength{\tabcolsep}{2.5pt}
\renewcommand{\arraystretch}{1.08}
\resizebox{\linewidth}{!}{%
\begin{tabular}{@{}lrrrrrrrrrrrrrrrr@{}}
\toprule
\multirow{2}{*}{Method} & \multicolumn{2}{c}{$\times2$} & \multicolumn{2}{c}{$\times2.6$} & \multicolumn{2}{c}{$\times3$} & \multicolumn{2}{c}{$\times3.4$} & \multicolumn{2}{c}{$\times4$} & \multicolumn{2}{c}{$\times6$} & \multicolumn{2}{c}{$\times8$} & \multicolumn{2}{c}{$\times10$} \\
\cmidrule(lr){2-3} \cmidrule(lr){4-5} \cmidrule(lr){6-7} \cmidrule(lr){8-9} \cmidrule(lr){10-11} \cmidrule(lr){12-13} \cmidrule(lr){14-15} \cmidrule(lr){16-17}
 & FID$\downarrow$ & LPIPS$\downarrow$ & FID$\downarrow$ & LPIPS$\downarrow$ & FID$\downarrow$ & LPIPS$\downarrow$ & FID$\downarrow$ & LPIPS$\downarrow$ & FID$\downarrow$ & LPIPS$\downarrow$ & FID$\downarrow$ & LPIPS$\downarrow$ & FID$\downarrow$ & LPIPS$\downarrow$ & FID$\downarrow$ & LPIPS$\downarrow$ \\ \midrule
Bicubic~\cite{bicubic} & 23.18 & 0.139 & 43.10 & 0.238 & 56.37 & 0.289 & 69.47 & 0.335 & 82.63 & 0.399 & 114.33 & 0.538 & 147.56 & 0.612 & 170.82 & 0.672 \\
LIIF~\cite{LIIF} & 4.88 & 0.077 & 16.53 & 0.133 & 30.12 & 0.170 & 43.22 & 0.203 & 58.78 & 0.246 & 100.55 & 0.355 & 134.14 & 0.423 & 160.71 & 0.486 \\
SADN~\cite{SADN} & \textbf{4.61} & 0.073 & 15.70 & 0.128 & 27.87 & 0.163 & 40.33 & 0.194 & 55.12 & 0.235 & 95.92 & 0.339 & 129.09 & 0.402 & 154.11 & 0.463 \\
IDM~\cite{IDM} & 7.60 & 0.067 & 15.26 & 0.111 & 24.31 & 0.145 & 32.97 & 0.171 & 44.81 & 0.247 & 77.86 & 0.298 & 107.60 & 0.354 & 120.01 & 0.431 \\
CiaoSR~\cite{CiaoSR} & 4.69 & 0.074 & 14.85 & 0.126 & 27.36 & 0.161 & 38.80 & 0.190 & 53.95 & 0.234 & 94.65 & 0.332 & 128.16 & 0.394 & 151.92 & 0.448 \\
LMF-LTE~\cite{LMF-LTE} & 4.77 & 0.070 & 15.27 & 0.125 & 27.19 & 0.160 & 39.28 & 0.192 & 54.50 & 0.235 & 94.15 & 0.346 & 123.28 & 0.420 & 144.86 & 0.490 \\
LDCSR~\cite{LDCSR} & 6.16 & 0.055 & 13.39 & 0.086 & 22.67 & 0.110 & 32.65 & 0.134 & 39.28 & 0.169 & 69.68 & 0.290 & 115.77 & 0.416 & 138.99 & 0.488 \\
HFPLD (ours) & 5.07 & \textbf{0.044} & \textbf{11.90} & \textbf{0.073} & \textbf{19.03} & \textbf{0.092} & \textbf{27.10} & \textbf{0.112} & \textbf{34.24} & \textbf{0.147} & \textbf{63.20} & \textbf{0.256} & \textbf{100.27} & \textbf{0.341} & \textbf{119.39} & \textbf{0.429} \\
\bottomrule
\end{tabular}}
\end{table*}

%% file: tables/DOTA-fs.tex
\begin{table*}[t]
\caption{Integer-scale comparison on DOTA. Models are transferred from AID without adaptation. PSNR is in dB. Mean ranks average the three scale-specific ranks over all 14 methods, with ties at displayed precision assigned their average rank. Bold marks column optima, including ties.}
\label{tab:DOTA-fs}
\centering\small
\setlength{\tabcolsep}{2.5pt}
\renewcommand{\arraystretch}{1.08}
\resizebox{\linewidth}{!}{%
\begin{tabular}{@{}llrrrrrrrrrrrr@{}}
\toprule
\multirow{2}{*}{Category} & \multirow{2}{*}{Method} & \multicolumn{3}{c}{$\times2$} & \multicolumn{3}{c}{$\times4$} & \multicolumn{3}{c}{$\times8$} & \multicolumn{3}{c}{Mean rank} \\
\cmidrule(lr){3-5} \cmidrule(lr){6-8} \cmidrule(lr){9-11} \cmidrule(lr){12-14}
 &  & PSNR$\uparrow$ & FID$\downarrow$ & LPIPS$\downarrow$ & PSNR$\uparrow$ & FID$\downarrow$ & LPIPS$\downarrow$ & PSNR$\uparrow$ & FID$\downarrow$ & LPIPS$\downarrow$ & PSNR$\downarrow$ & FID$\downarrow$ & LPIPS$\downarrow$ \\ \midrule
Interpolation & Bicubic~\cite{bicubic} & 35.98 & 23.18 & 0.139 & 30.25 & 82.63 & 0.399 & 26.78 & 147.56 & 0.612 & 11.00 & 13.67 & 14.00 \\ \midrule
\multirow{6}{*}{Fixed scale} & HAT-L~\cite{HAT-L} & 39.88 & \textbf{4.49} & 0.073 & 33.46 & 55.63 & 0.236 & 28.73 & 130.02 & 0.407 & 3.33 & 7.33 & 9.17 \\
 & SR3~\cite{SR3} & 38.20 & 4.84 & 0.050 & 31.30 & 41.59 & 0.200 & 20.41 & \textbf{91.96} & 0.373 & 10.50 & \textbf{3.33} & 3.67 \\
 & ESRGAN~\cite{ESRGAN} & 37.74 & 5.29 & 0.056 & 31.63 & 66.97 & 0.235 & 27.51 & 155.72 & 0.421 & 8.00 & 12.00 & 7.67 \\
 & EDiffSR~\cite{EDiffSR} & 35.19 & 10.00 & 0.057 & 27.88 & 53.12 & 0.301 & 24.47 & 110.96 & 0.483 & 13.00 & 8.00 & 10.67 \\
 & SPSR~\cite{SPSR} & 36.80 & 6.21 & \textbf{0.033} & 28.50 & 44.31 & 0.170 & 22.60 & 96.70 & 0.357 & 12.33 & 5.67 & 2.33 \\
 & TTST~\cite{TTST} & 39.25 & 4.61 & 0.068 & 33.22 & 53.86 & 0.232 & 28.54 & 130.29 & 0.430 & 5.00 & 6.83 & 8.33 \\ \midrule
\multirow{7}{*}{Continuous scale} & LIIF~\cite{LIIF} & 38.93 & 4.88 & 0.077 & 32.84 & 58.78 & 0.246 & 28.45 & 134.14 & 0.423 & 6.00 & 10.33 & 11.67 \\
 & SADN~\cite{SADN} & 39.96 & 4.61 & 0.073 & 33.51 & 55.12 & 0.235 & 28.86 & 129.09 & 0.402 & 2.00 & 7.17 & 8.17 \\
 & IDM~\cite{IDM} & 34.93 & 7.60 & 0.067 & 31.49 & 44.81 & 0.247 & 27.06 & 107.60 & 0.354 & 10.33 & 7.00 & 7.00 \\
 & CiaoSR~\cite{CiaoSR} & \textbf{40.02} & 4.69 & 0.074 & \textbf{33.63} & 53.95 & 0.234 & \textbf{29.01} & 128.16 & 0.394 & \textbf{1.00} & 6.67 & 7.67 \\
 & LMF-LTE~\cite{LMF-LTE} & 39.46 & 4.77 & 0.070 & 33.35 & 54.50 & 0.235 & 28.80 & 123.28 & 0.420 & 3.67 & 7.00 & 8.67 \\
 & LDCSR~\cite{LDCSR} & 37.28 & 6.16 & 0.055 & 30.75 & 39.28 & 0.169 & 25.65 & 115.77 & 0.416 & 10.67 & 6.00 & 4.67 \\
 & HFPLD (ours) & 38.20 & 5.07 & 0.044 & 31.74 & \textbf{34.24} & \textbf{0.147} & 26.56 & 100.27 & \textbf{0.341} & 8.17 & 4.00 & \textbf{1.33} \\
\bottomrule
\end{tabular}}
\end{table*}

%% file: tables/DIOR-cs.tex
\begin{table*}[t]
\caption{Continuous models on DIOR at eight test scales. All weights are transferred from AID without adaptation. Bold marks the lowest value in each column. The training range ends at $\times8$.}
\label{tab:DIOR-cs}
\centering\small
\setlength{\tabcolsep}{2.5pt}
\renewcommand{\arraystretch}{1.08}
\resizebox{\linewidth}{!}{%
\begin{tabular}{@{}lrrrrrrrrrrrrrrrr@{}}
\toprule
\multirow{2}{*}{Method} & \multicolumn{2}{c}{$\times2$} & \multicolumn{2}{c}{$\times2.6$} & \multicolumn{2}{c}{$\times3$} & \multicolumn{2}{c}{$\times3.4$} & \multicolumn{2}{c}{$\times4$} & \multicolumn{2}{c}{$\times6$} & \multicolumn{2}{c}{$\times8$} & \multicolumn{2}{c}{$\times10$} \\
\cmidrule(lr){2-3} \cmidrule(lr){4-5} \cmidrule(lr){6-7} \cmidrule(lr){8-9} \cmidrule(lr){10-11} \cmidrule(lr){12-13} \cmidrule(lr){14-15} \cmidrule(lr){16-17}
 & FID$\downarrow$ & LPIPS$\downarrow$ & FID$\downarrow$ & LPIPS$\downarrow$ & FID$\downarrow$ & LPIPS$\downarrow$ & FID$\downarrow$ & LPIPS$\downarrow$ & FID$\downarrow$ & LPIPS$\downarrow$ & FID$\downarrow$ & LPIPS$\downarrow$ & FID$\downarrow$ & LPIPS$\downarrow$ & FID$\downarrow$ & LPIPS$\downarrow$ \\ \midrule
Bicubic~\cite{bicubic} & 18.71 & 0.192 & 29.71 & 0.315 & 38.97 & 0.375 & 49.75 & 0.426 & 65.41 & 0.499 & 109.10 & 0.650 & 131.50 & 0.720 & 150.50 & 0.786 \\
LIIF~\cite{LIIF} & 7.86 & 0.123 & 12.70 & 0.202 & 16.03 & 0.250 & 21.50 & 0.292 & 34.38 & 0.349 & 89.80 & 0.487 & 124.24 & 0.561 & 151.65 & 0.625 \\
SADN~\cite{SADN} & 7.36 & 0.118 & 12.04 & 0.195 & 15.30 & 0.241 & 20.53 & 0.282 & 32.61 & 0.336 & 85.26 & 0.474 & 119.95 & 0.547 & 148.12 & 0.611 \\
IDM~\cite{IDM} & 10.98 & 0.108 & 13.69 & 0.158 & 16.23 & 0.205 & 19.28 & 0.236 & 26.98 & 0.284 & 64.73 & 0.392 & 97.36 & 0.452 & 108.48 & 0.535 \\
CiaoSR~\cite{CiaoSR} & 7.36 & 0.118 & 11.96 & 0.194 & 15.16 & 0.239 & 20.14 & 0.279 & 32.17 & 0.334 & 82.33 & 0.465 & 117.08 & 0.535 & 147.07 & 0.599 \\
LMF-LTE~\cite{LMF-LTE} & \textbf{7.16} & 0.115 & \textbf{11.63} & 0.192 & 14.76 & 0.238 & 19.87 & 0.278 & 32.07 & 0.335 & 84.46 & 0.479 & 117.48 & 0.562 & 141.12 & 0.634 \\
LDCSR~\cite{LDCSR} & 10.02 & 0.074 & 13.86 & 0.107 & 15.53 & 0.135 & 18.42 & 0.161 & 24.16 & 0.212 & 50.57 & 0.318 & 76.66 & 0.442 & 100.33 & 0.498 \\
HFPLD (ours) & 8.20 & \textbf{0.063} & 13.15 & \textbf{0.097} & \textbf{14.74} & \textbf{0.120} & \textbf{17.54} & \textbf{0.143} & \textbf{22.62} & \textbf{0.180} & \textbf{46.28} & \textbf{0.295} & \textbf{69.17} & \textbf{0.375} & \textbf{88.45} & \textbf{0.473} \\
\bottomrule
\end{tabular}}
\end{table*}

%% file: tables/DIOR-fs.tex
\begin{table*}[t]
\caption{Integer-scale comparison on DIOR. Models are transferred from AID without adaptation. PSNR is in dB. Mean ranks average the three scale-specific ranks over all 14 methods, with ties at displayed precision assigned their average rank. Bold marks column optima, including ties.}
\label{tab:DIOR-fs}
\centering\small
\setlength{\tabcolsep}{2.5pt}
\renewcommand{\arraystretch}{1.08}
\resizebox{\linewidth}{!}{%
\begin{tabular}{@{}llrrrrrrrrrrrr@{}}
\toprule
\multirow{2}{*}{Category} & \multirow{2}{*}{Method} & \multicolumn{3}{c}{$\times2$} & \multicolumn{3}{c}{$\times4$} & \multicolumn{3}{c}{$\times8$} & \multicolumn{3}{c}{Mean rank} \\
\cmidrule(lr){3-5} \cmidrule(lr){6-8} \cmidrule(lr){9-11} \cmidrule(lr){12-14}
 &  & PSNR$\uparrow$ & FID$\downarrow$ & LPIPS$\downarrow$ & PSNR$\uparrow$ & FID$\downarrow$ & LPIPS$\downarrow$ & PSNR$\uparrow$ & FID$\downarrow$ & LPIPS$\downarrow$ & PSNR$\downarrow$ & FID$\downarrow$ & LPIPS$\downarrow$ \\ \midrule
Interpolation & Bicubic~\cite{bicubic} & 32.48 & 18.71 & 0.192 & 26.95 & 65.41 & 0.499 & 23.98 & 131.50 & 0.720 & 10.67 & 14.00 & 14.00 \\ \midrule
\multirow{6}{*}{Fixed scale} & HAT-L~\cite{HAT-L} & 35.83 & 7.40 & 0.118 & 29.18 & 32.68 & 0.337 & 25.32 & 120.20 & 0.548 & 4.67 & 9.00 & 11.33 \\
 & SR3~\cite{SR3} & 34.15 & 8.24 & 0.069 & 27.67 & 25.55 & 0.268 & 21.00 & 79.40 & 0.433 & 10.17 & 4.67 & 3.67 \\
 & ESRGAN~\cite{ESRGAN} & 34.15 & 8.91 & 0.080 & 27.97 & 36.93 & 0.310 & 24.52 & 124.18 & 0.498 & 7.50 & 11.33 & 6.33 \\
 & EDiffSR~\cite{EDiffSR} & 32.51 & 9.96 & 0.056 & 24.92 & 32.46 & 0.332 & 22.70 & 79.95 & 0.459 & 12.67 & 8.00 & 5.17 \\
 & SPSR~\cite{SPSR} & 33.01 & 9.39 & \textbf{0.047} & 25.54 & 30.60 & 0.203 & 20.81 & 82.82 & 0.405 & 12.33 & 6.67 & \textbf{1.67} \\
 & TTST~\cite{TTST} & \textbf{35.93} & 7.22 & 0.113 & 29.25 & 31.59 & 0.332 & 25.22 & 120.08 & 0.528 & 3.67 & 6.00 & 7.83 \\ \midrule
\multirow{7}{*}{Continuous scale} & LIIF~\cite{LIIF} & 35.62 & 7.86 & 0.123 & 29.01 & 34.38 & 0.349 & 25.24 & 124.24 & 0.561 & 5.67 & 10.33 & 12.67 \\
 & SADN~\cite{SADN} & 35.86 & 7.36 & 0.118 & 29.25 & 32.61 & 0.336 & 25.41 & 119.95 & 0.547 & 3.50 & 7.50 & 10.67 \\
 & IDM~\cite{IDM} & 31.54 & 10.98 & 0.108 & 27.56 & 26.98 & 0.284 & 23.79 & 97.36 & 0.452 & 11.00 & 7.67 & 5.67 \\
 & CiaoSR~\cite{CiaoSR} & \textbf{35.93} & 7.36 & 0.118 & \textbf{29.33} & 32.17 & 0.334 & \textbf{25.49} & 117.08 & 0.535 & \textbf{1.17} & 6.17 & 9.67 \\
 & LMF-LTE~\cite{LMF-LTE} & 35.88 & \textbf{7.16} & 0.115 & 29.31 & 32.07 & 0.335 & 25.44 & 117.48 & 0.562 & 2.33 & 5.33 & 10.67 \\
 & LDCSR~\cite{LDCSR} & 32.77 & 10.02 & 0.074 & 26.51 & 24.16 & 0.212 & 22.85 & 76.66 & 0.442 & 11.33 & 5.33 & 4.00 \\
 & HFPLD (ours) & 34.37 & 8.20 & 0.063 & 27.94 & \textbf{22.62} & \textbf{0.180} & 23.53 & \textbf{69.17} & \textbf{0.375} & 8.33 & \textbf{3.00} & \textbf{1.67} \\
\bottomrule
\end{tabular}}
\end{table*}

%% file: tables/Ablation.tex
\begin{table*}[t]
\caption{Prior routing on AID. LDM and SR indicate which branch receives the prior. Model 3 replaces the learned adapter with bicubic resizing and direct fusion. PSNR is in dB. Bold marks the best reported value, including ties.}
\label{tab:ablation_guidance}
\centering\small
\setlength{\tabcolsep}{2.5pt}
\renewcommand{\arraystretch}{1.08}
\resizebox{\linewidth}{!}{%
\begin{tabular}{@{}lcccrrrrrrrrrrrr@{}}
\toprule
\multirow{2}{*}{Variant} & \multicolumn{3}{c}{Prior guidance} & \multicolumn{3}{c}{$\times2.6$} & \multicolumn{3}{c}{$\times3.4$} & \multicolumn{3}{c}{$\times4$} & \multicolumn{3}{c}{$\times8$} \\
\cmidrule(lr){2-4} \cmidrule(lr){5-7} \cmidrule(lr){8-10} \cmidrule(lr){11-13} \cmidrule(lr){14-16}
 & LDM & SR & Adapter & PSNR$\uparrow$ & FID$\downarrow$ & LPIPS$\downarrow$ & PSNR$\uparrow$ & FID$\downarrow$ & LPIPS$\downarrow$ & PSNR$\uparrow$ & FID$\downarrow$ & LPIPS$\downarrow$ & PSNR$\uparrow$ & FID$\downarrow$ & LPIPS$\downarrow$ \\ \midrule
LDCSR & $\times$ & $\times$ & $\times$ & 31.23 & 7.09 & 0.104 & 29.08 & 16.94 & 0.151 & 27.30 & 24.28 & 0.182 & 23.76 & 69.08 & 0.408 \\
Model 1 & $\checkmark$ & $\times$ & $\checkmark$ & 31.28 & 6.99 & 0.097 & 29.28 & 14.68 & 0.137 & 27.54 & 21.14 & \textbf{0.167} & 23.78 & 55.31 & 0.360 \\
Model 2 & $\times$ & $\checkmark$ & $\times$ & 31.42 & 7.11 & 0.106 & 29.31 & 16.06 & 0.170 & 28.15 & 22.58 & 0.210 & 23.85 & 66.33 & 0.386 \\
Model 3 & $\checkmark$ & $\checkmark$ & $\times$ & 31.44 & 7.01 & 0.102 & 29.37 & 15.46 & 0.145 & 28.22 & 21.90 & 0.173 & 23.80 & 62.77 & 0.395 \\
HFPLD & $\checkmark$ & $\checkmark$ & $\checkmark$ & \textbf{31.56} & \textbf{6.91} & \textbf{0.094} & \textbf{29.41} & \textbf{14.21} & \textbf{0.135} & \textbf{28.24} & \textbf{20.93} & \textbf{0.167} & \textbf{23.88} & \textbf{52.25} & \textbf{0.359} \\
\bottomrule
\end{tabular}}
\end{table*}

%% file: tables/Complexity.tex
\begin{table}[t]
    \centering
    \caption{Reported inference time and parameter count at $\times4$ on AID. Runtime is in seconds and model size is in millions of parameters.}
    \label{tab:complexity}
\resizebox{\linewidth}{!}{%
\begin{tabular}{@{}cccc@{}}
\toprule
Category                          & Methods & Runtime (s) & Parameters (M) \\ \midrule
\multirow{6}{*}{Regression} & LIIF~\cite{LIIF} & 0.0575      & 22.3       \\  
                                  & SADN~\cite{SADN} & 0.0581      & 7.6        \\  
                                  & HAT-L~\cite{HAT-L} & 0.2474      & 40.3       \\  
                                  & TTST~\cite{TTST} & 0.1196      & 18.9       \\  
                                  & CiaoSR~\cite{CiaoSR} & 0.4335      & 14.7       \\  
                                  & LMF-LTE~\cite{LMF-LTE} & 0.4834      & 11.82      \\ \midrule
\multirow{2}{*}{Adversarial}        & ESRGAN~\cite{ESRGAN} & 0.0487      & 16.7       \\  
                                  & SPSR    & 0.1216      & 24.8       \\ \midrule
\multirow{5}{*}{Diffusion}  & SR3~\cite{SR3} & 143.1442    & 92.56      \\  
                                  & EDiffSR~\cite{EDiffSR} & 13.5648     & 26.79      \\  
                                  & IDM~\cite{IDM} & 160.0196    & 111.34     \\  
                                  & LDCSR~\cite{LDCSR} & 0.2082      & 31.25      \\  
                                  & HFPLD (ours) & 0.2534      & 34.20      \\ \bottomrule
\end{tabular}}
\end{table}